%% file: iclr2027_conference.tex
\documentclass{article} 
\usepackage{iclr2027_conference,times}

\input{math_commands.tex}

\usepackage{hyperref}
\usepackage{url}

\usepackage{subcaption}
\usepackage{graphicx}
\usepackage{booktabs}
\usepackage{threeparttable}
\usepackage{multirow}
\usepackage{wrapfig}
\usepackage{enumitem}
\usepackage{algorithm}
\usepackage{algpseudocode}

\def\Revision#1{{#1}}

\title{ARGO: A Regional-Global Joint Method for Region-Flexible Weather Forecasting}

\author{%
  Yifei Ding\textsuperscript{1}\thanks{These authors contributed equally.\quad\textsuperscript{\ensuremath{\dagger}}Corresponding author}\hphantom{$^{\ast}$},
  Jindong Tian\textsuperscript{1}\footnotemark[1]\hphantom{$^{\ast}$},
  Ronghui Xu\textsuperscript{1},
  Chenjuan Guo\textsuperscript{1},
  Bin Yang\textsuperscript{1}\footnotemark[2]\\
  {\normalfont \textsuperscript{1}East China Normal University}\\
  {\normalfont\ttfamily \{yfding,jdtian,rhxu\}@stu.ecnu.edu.cn}\\
  {\normalfont\ttfamily \{cjguo,byang\}@dase.ecnu.edu.cn}%
}

\iclrfinalcopy 
\begin{document}

\maketitle

\begin{abstract}
Regional weather forecasting is crucial for many domains such as transportation, energy and disaster prevention. 
Existing data-driven methods typically perform global forecasting directly or build weather forecasting systems tailored to specific regions.
However these paradigms present two key limitations: 
(1) generalization across regions with different geographical locations and spatial extents, and (2) filtering relevant global information to guide regional prediction.
To address these challenges, we propose ARGO, a regional--global joint method for region-flexible weather forecasting. To support regions with varying locations and spatial extents, ARGO combines Geo-aware Position Encoding (GaPE), random regional sampling, and an auxiliary alignment loss to learn transferable forecasting patterns and compatible geographical representations. To filter global information, a Global Token Router (GTR) selects relevant nearby and remote tokens while retaining broad global context, followed by latent-space cross-attention for regional--global fusion.
Experiments at 0.25$^\circ$ resolution show that ARGO outperforms state-of-the-art baselines in regional forecasting and generalizes across different regions without retraining from scratch. 
\end{abstract}

\section{Introduction}

Weather is closely intertwined with human daily life~\citep{tian2025airquality, E2E-weather}. Various applications, including energy management~\citep{xu2024windpower, Uniwind} and transportation planning~\citep{wolfson2006aviation}, focus on \textbf{regional weather forecasting} (RWF), which provides high-resolution, location-specific predictions of atmospheric evolution.

\begin{wrapfigure}{r}{0.5\columnwidth}
\vspace{-8pt}
\centering
\includegraphics[width=\linewidth]{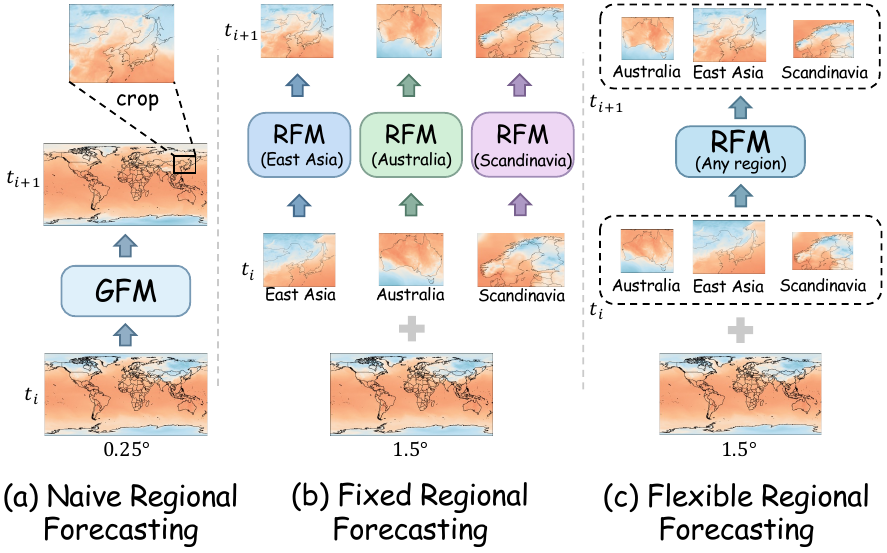}
\caption{\Revision{Different settings for regional weather forecasting. (a) Cropping from global forecasting. (b) Fixed regional-global joint forecasting. (c) Regional-global joint forecasting for an arbitrary region.}}
\vspace{-8pt}
\label{fig:glob}
\end{wrapfigure}

Traditional weather forecasting relies on numerical weather prediction (NWP). It solves atmospheric governing equations under initial and boundary conditions and external forcings related with target regions but requires labor-intensive expert design and calibration of physical parameterizations~\citep{bauer2015quiet,skamarock2008time,IFS}. Recent data-driven models have advanced weather forecasting substantially~\citep{panguweather,graphcast,stormer,tian2026arrow}, but mostly focus on \textbf{global weather forecasting} (GWF), leaving regional weather forecasting comparatively underexplored. A straightforward approach from global to regional forecasting is to first perform global forecasting and then crop the target region from the global prediction, as illustrated in Figure~\ref{fig:glob}(a). However, the cropped forecast is limited by the coarse resolution of the GWF. Increasing the global resolution will incur substantial computational and memory costs over the entire globe. For example, increasing the resolution from $0.25^\circ$ to $0.1^\circ$ results in approximately $6.25\times$ more grid points. 
This motivates us to develop fine-grained regional weather forecasting guided by coarse global fields, which presents two important limitations:


\textbf{Cross-Region Generalization.}
Generalizing across target regions requires a single model to produce accurate forecasts for regions with different geographical locations and spatial extents without being trained from scratch for each region. 
Existing regional-global forecasting methods are typically trained on a predefined target region, as illustrated in Figure~\ref{fig:glob}(b)~\citep{oneforecast,stcast}. 
Such training exposes the model to a restricted range of geographical conditions and regional--global relationships. 
Applying such methods to a new region often requires region-specific training or adaptation, making it costly to serve diverse regional forecasting needs. 
Therefore, this motivates us to develop a region-global joint forecasting model with cross-region generalization, as illustrated in Figure~\ref{fig:glob}(c). 
It requires both learning fine-grained atmospheric evolving patterns across diverse regions and consistently representing their geographical relationships with the coarse global field.

\textbf{Relevant Global Information Filtering.}
Regional atmospheric evolution depends not only on local conditions but also on large-scale circulation and remote atmospheric forcing, making global background information essential for accurate regional forecasting~\citep{stormcast}. Existing approaches incorporate all available global information through input concatenation or representation fusion~\citep{indiaweatherbench,oneforecast,stcast}. Although these operations provide access to global context, they do not explicitly distinguish relevant information from redundant or weakly related signals prior to fusion. Consequently, passing excessive global information to the regional model \Revision{would} hinder its ability to identify useful predictive guidance. Conversely, restricting global predictions to a fixed neighborhood around the target region \Revision{would} exclude relevant remote processes. These limitations motivate filtering global information based on the current regional state while preserving the broader atmospheric context necessary for accurate prediction.

In this paper, we propose \textbf{ARGO}, \textbf{A} \textbf{R}egional--\textbf{G}lobal joint forecasting method for region-flexible weather f\textbf{O}recasting. To address the first challenge, ARGO combines Geo-aware Position Encoding (GaPE), random regional sampling, and an auxiliary alignment loss. We first pretrain a forecasting backbone on coarse global fields and provide global information for the regional model. GaPE represents regional and global token positions using their geographical coordinates and respects longitude periodicity, allowing their positional relationships to remain meaningful when the target region changes. During regional training, we randomly sample target regions so that the same model learns from different geographical conditions and their associated global backgrounds. The alignment loss further regularizes the regional and global encoder--head mappings toward a common zero-increment reference, encouraging compatible representations for their interaction. Together, these designs support the transfer of learned forecasting capabilities across target regions.

We introduce a \textbf{Global Token Router (GTR)} followed by cross-attention in the latent space. 
GTR partitions the regional grid into subregions and uses their pooled features to select remote global tokens according to the current weather state. It additionally retains nearby tokens based on spherical distance and supplements them with area-weighted background tokens, preserving local details, dynamic remote signals, and coarse global context. The resulting compact candidate set is processed by GaPE-equipped cross-attention. Although regional tokens within each subregion share the same candidates, they independently determine how to attend to them, preserving fine-grained regional--global interactions. This design avoids dense interaction with every global token while maintaining access to relevant global information. In summary, our contributions can be summarized as follows:
\begin{itemize}[leftmargin=*]
\item We propose ARGO, \textbf{A} \textbf{R}egional--\textbf{G}lobal joint method for region-flexible weather f\textbf{O}recasting. It includes Geo-aware Position Encoding with Random Region Sampling and Auxiliary Alignment Loss, supporting cross-region generalization without training from scratch.
\item To filter global information according to geographical proximity and the current weather state, we introduce Global Token Router. Followed by latent-space cross-attention, it can integrate the selected coarse global information into regional forecasts.
\item All experiments are conducted at a spatial resolution of 0.25$^\circ$ for fine-grained regional forecasting and 1.5$^\circ$ for coarse-resolution global forecasting. The results demonstrate improved regional forecasting accuracy over state-of-the-art baselines and effective generalization to a target region excluded from regional training.
\end{itemize}

\section{Preliminaries}

\subsection{Problem Statement}

Regional weather forecasting aims to predict future atmospheric states over a target region using both regional observations and the corresponding global background. Let $R_t \in \mathbb{R}^{c\times h\times w}$ and $G_t \in \mathbb{R}^{C\times H\times W}$ denote the regional and global states at time $t$, respectively, where $c$ and $C$ are the numbers of regional and global input channels. Here, $h\times w$ and $H\times W$ are the regional and global spatial grid sizes. Given a base forecast interval $\delta\in\{6\mathrm{h},12\mathrm{h},24\mathrm{h}\}$, we define a global forecasting model $g(\cdot;\delta)$ and a regional forecasting model $f(\cdot,\cdot;\delta)$. Rather than predicting the future states directly, they predict the corresponding weather increments:
\begin{equation}
g(G_t;\delta) = G_{t+\delta}-G_t,
\qquad
f(R_t,G_t;\delta) = R_{t+\delta}-R_t.
\end{equation}

\subsection{Related Work}

\textbf{Global Weather Forecasting.}
Numerical weather prediction (NWP) forecasts atmospheric evolution by assimilating observations and numerically solving discretized governing equations. Operational systems such as the ECMWF Integrated Forecasting System (IFS) provide skillful medium-range forecasts, but require substantial computational resources at high spatial resolutions~\citep{bauer2015quiet,IFS}. With the availability of ERA5~\citep{hersbach2020era5} and WeatherBench2~\citep{weatherbench2}, data-driven forecasting has progressed rapidly. Representative methods include the neural-operator-based FourCastNet~\citep{fourcastnet}, the Transformer-based Pangu-Weather~\citep{panguweather}, the graph-based GraphCast~\citep{graphcast}, and the cascaded FuXi system~\citep{fuxi}. These models achieve competitive global forecasts at substantially lower inference cost. However, most operate at a fixed global resolution, making it inefficient to obtain finer predictions only for selected regions; directly cropping global forecasts also cannot recover unresolved local structures.

\textbf{Data-driven Regional Forecasting and Geographical Modeling.}
Regional forecasting resolves finer local dynamics and typically relies on large-scale background fields or boundary conditions from a global model~\citep{skamarock2008time}. Recent data-driven approaches either downscale coarse fields, as in CorrDiff~\citep{corrdiff}, or learn autoregressive regional dynamics with global guidance, as in StormCast~\citep{stormcast} and YingLong~\citep{yinglong}. STCast~\citep{stcast} introduces Spatial-Aligned Attention (SAA), which initializes a learnable regional--global distribution using geographical distance and refines it through cross-attention. \Revision{However, its learned alignment is tied to a fixed target region and grid, limiting direct transfer to other regions or resolutions.}
\Revision{Beyond spatial alignment, regional--global fusion also requires selecting useful global tokens. Related sparse-attention methods include BiFormer~\citep{biformer}, which routes image regions; Native Sparse Attention~\citep{native_sparse_attention}, which combines compression and selection; and FlexPrefill~\citep{flexprefill}, which adapts sparse patterns to each input. Regional forecasting further requires selecting nearby and relevant remote information across coarse global and high-resolution regional grids.}

\section{Methodology}

\subsection{Model Overview}

\begin{figure*}[t]
\centering
\includegraphics[width=0.9\textwidth]{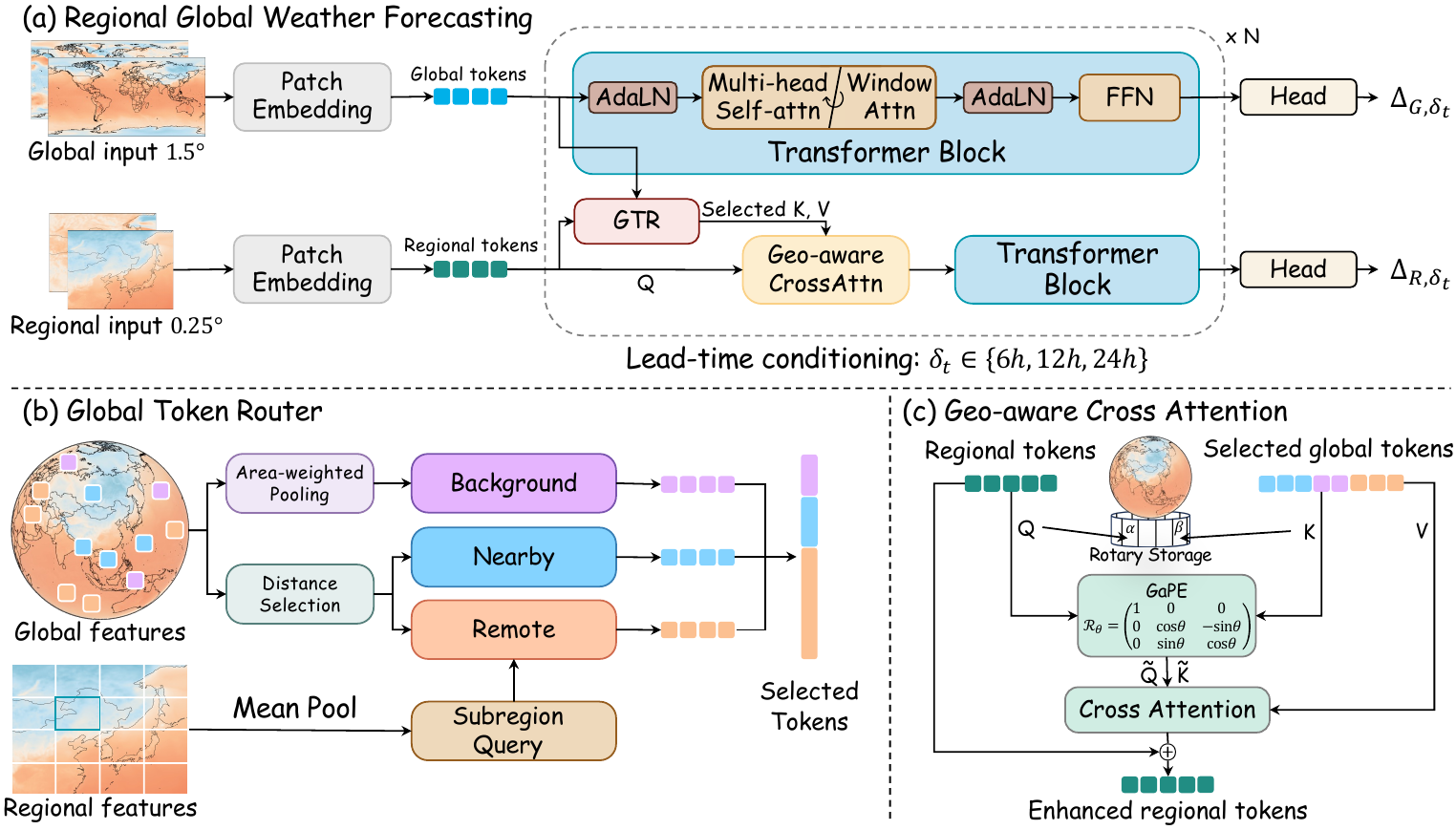} 
\caption{\Revision{Overview of ARGO. (a) Regional--global joint weather forecasting combines a coarse global branch with a high-resolution regional branch. (b) The Global Token Router selects nearby and weather-relevant remote tokens and retains pooled global background tokens. (c) Geo-aware cross-attention uses GaPE to fuse the selected global tokens into regional features.}}
\vspace{-2pt}
\label{fig:model}
\end{figure*}

To better incorporate global background information into high-resolution regional forecasts and enable generalization across target regions, we propose ARGO, \Revision{\textbf{A} \textbf{R}egional--\textbf{G}lobal joint method for region-flexible weather f\textbf{O}recasting.} As shown in Figure~\ref{fig:model}, ARGO comprises three main components:

\begin{itemize}[noitemsep, topsep=0pt, leftmargin=*]
\item \textbf{Regional-Global Joint Weather Forecasting.} To provide an evolving global background for regional prediction, we pretrain a coarse-resolution global branch to predict weather increments at multiple forecast intervals. Its patch tokens pass through alternating global and window-based Transformer blocks, capturing large-scale atmospheric dependencies and local spatial structures. A high-resolution regional branch uses the same forecasting architecture and is trained for regional prediction. GaPE represents token locations through geographical coordinates, while random regional sampling exposes the regional branch to different locations and spatial extents.

\item \textbf{Effective Global Information Selection.} Before each regional forecasting block, the Global Token Router (GTR) forms a compact candidate set for each regional subregion. It retains nearby global tokens, selects weather-relevant remote tokens according to the current features, and adds pooled tokens that summarize the global background. Selective geo-aware cross-attention then uses regional tokens as queries and the selected global tokens as keys and values. GaPE encodes their geographical positions, while router scores bias the attention toward relevant candidates. Each regional token independently attends to the shared candidate set, preserving fine-grained interactions without processing the entire global grid.

\item \textbf{Training Objective.} To encourage compatible global and regional token representations, we use a common objective that combines forecast-increment prediction with zero-increment reconstruction. Training then proceeds in three stages. We first pretrain the global branch on coarse-resolution data; next, we freeze it and train the regional branch and fusion modules for single-step prediction under the chosen regional sampling setting. Finally, we unfreeze the global branch and jointly fine-tune both branches over two autoregressive steps, helping them adapt to errors in their own forecasts.
\end{itemize}

\subsection{Regional-Global Joint Weather Forecasting}

\subsubsection{Global Weather Forecasting Pre-training}
\label{sec:global_pretraining}

The global and regional branches share the same forecasting backbone, as shown in Figure~\ref{fig:model}. Each weather field is divided into non-overlapping $P\times P$ patches and embedded as tokens. Alternating standard ViT and window-based Transformer blocks model large-scale dependencies and local structures, with each block conditioned on the forecast interval $\delta\in\{6\mathrm{h},12\mathrm{h},24\mathrm{h}\}$. A linear head predicts the weather increment. We first pretrain the backbone on coarse global fields and use its weights to initialize regional forecasting. Tokenization and block details are given in Appendix~\ref{app:backbone}.

\subsubsection{Regional Weather Forecasting}
\label{sec:regional_forecasting}

\textbf{Geo-aware Position Encoding (GaPE).} To encode the geographical relationships between regional and global tokens, we propose GaPE. For an angle $\theta$, we define
\begin{equation}
    p_\theta=(1,\cos\theta,\sin\theta)^\top,
    \qquad
    p_\alpha^\top p_\beta=1+\cos(\alpha-\beta).
\end{equation}
Thus, similarity is periodic in the angular difference.

Equivalently, we use the rotation matrix
\begin{equation}
    \mathcal{R}_\theta=
    \begin{pmatrix}
    1 & 0 & 0 \\
    0 & \cos\theta & -\sin\theta \\
    0 & \sin\theta & \cos\theta
    \end{pmatrix},
\end{equation}
since $p_{\alpha+\Delta\alpha}=\mathcal{R}_{\Delta\alpha}p_\alpha$, rotated queries and keys satisfy
\begin{equation}
    (\mathcal{R}_\alpha q)^\top(\mathcal{R}_\beta k)
    =q^\top\mathcal{R}_{\beta-\alpha}k,
\end{equation}
Hence attention depends on relative angle. With $d_h=3\kappa_1$, we apply the rotation to each three-dimensional group:
\begin{equation}
    \tilde q=\operatorname{diag}(
    \underbrace{\mathcal{R}_\alpha,\ldots,\mathcal{R}_\alpha}_{\kappa_1\ \mathrm{blocks}}
    )q.
\end{equation}
Figure~\ref{fig:compare} shows that GaPE preserves similarity across the longitude boundary, unlike standard RoPE~\citep{roformer}.

For longitude $\lambda$ and latitude $\phi$, we split an even head dimension equally, giving $d_h=6\kappa$ and $\kappa$ three-dimensional groups per coordinate. GaPE applies the corresponding rotation to each group:
\begin{equation}
    \mathcal{G}(\lambda,\phi)
    =\operatorname{diag}(
    \underbrace{\mathcal{R}_\phi,\ldots,\mathcal{R}_\phi}_{\kappa\ \mathrm{blocks}},
    \underbrace{\mathcal{R}_\lambda,\ldots,\mathcal{R}_\lambda}_{\kappa\ \mathrm{blocks}}
    ),\qquad
    \tilde q_i=\mathcal{G}(\lambda_i,\phi_i)q_i,
    \qquad
    \tilde k_j=\mathcal{G}(\lambda_j,\phi_j)k_j.
\end{equation}
Regional queries and global keys thus interact according to their relative geographical positions. \Revision{Further details are provided in Appendix~\ref{app:gape_details}.}

\textbf{Random Regional Sampling.} Because GaPE derives positional relationships from geographical coordinates, the regional model can process windows at different locations. To exploit this flexibility and learn weather patterns across regions, we consider three regional training settings. In full-shot, the regional training data always come from a fixed target region. In few-shot, we randomly sample crops across the global $0.25^\circ$ grid, with heights of 64--150 latitude grid points and widths of 80--200 longitude grid points; these crops \Revision{would} overlap the target region. Zero-shot uses the same sampling range but rejects crops intersecting the target region or its 20-grid-point buffer. All three settings are validated and tested on the same fixed target region.

\subsection{Effective Global Information Selection}

\subsubsection{Global Token Router (GTR)}
\label{sec:global_token_router}

To capture global information efficiently, we introduce a global token router (GTR). At each forecasting block, GTR builds a compact global candidate set for each regional subregion. Let $x_{R,i},x_{G,j}\in\mathbb{R}^{d}$ denote regional and global token features, omitting the layer index. We divide the regional grid into $4\times4$ subregions $\{\mathcal{I}_r\}$ and mean-pool their valid features. A lightweight router scores each global token by content relevance:
\begin{equation}
\begin{aligned}
\bar{x}_{R,r} = \frac{1}{|\mathcal{I}_r|}
   \sum_{i \in \mathcal{I}_r} x_{R,i},\quad
u_{rj} = \frac{
   \bigl(W_q^s\operatorname{LN}(\bar{x}_{R,r})\bigr)^\top
   \bigl(W_k^s\operatorname{LN}(x_{G,j})\bigr)
   }{\sqrt{d_s}},\quad
s_{rj} = 2\tanh\!\left(\frac{u_{rj}}{2}\right).
\end{aligned}
\label{eq:routing_score}
\end{equation}
Here $d_s=32$ is the projection dimension; the bounded score $s_{rj}$ selects candidates and biases cross-attention.

\textbf{Nearby and remote tokens.} The normalized mean of a subregion's three-dimensional unit position vectors defines its spherical center. Its $K_n=64$ nearest global tokens by great-circle distance form $\mathcal{N}_r$; from the remainder, we select the $K_f=128$ highest-scoring tokens:
\begin{equation}
\mathcal{F}_r =
\operatorname{TopK}_{j \notin \mathcal{N}_r}(s_{rj},K_f).
\label{eq:remote_selection}
\end{equation}
Here, \emph{remote} means outside $\mathcal{N}_r$; selection depends on current features and is repeated at each block.

\textbf{Global background.} To retain broad context, we divide the global token grid into $4\times8$ cells $\{\mathcal{C}_m\}$ and pool each with latitude-based area weights:
\begin{equation}
b_m = \sum_{j \in \mathcal{C}_m} w_{mj}x_{G,j},
\qquad
w_{mj} = \frac{\max(\cos\phi_j,\epsilon)}
{\sum_{j' \in \mathcal{C}_m}\max(\cos\phi_{j'},\epsilon)},
\label{eq:global_background}
\end{equation}
Here, $\phi_j$ is latitude and $\epsilon=10^{-6}$. Each pooled token uses its normalized, area-weighted spherical centroid as its position. The 32 background tokens form $\mathcal{B}$, giving $\mathcal{S}_r=\mathcal{N}_r\cup\mathcal{F}_r\cup\mathcal{B}$ with 224 candidates. Tokens in one subregion share this set but attend independently. Background scores use \Revision{Eq.~(\ref{eq:routing_score})} with $b_m$ in place of $x_{G,j}$.

\textbf{Training the router.} From scratch, we use all global tokens plus background for five epochs, then reduce the remote budget through 512 and 256 (five epochs each) to 128. Sparse training reserves eight remote slots for random unselected candidates; inference uses only top-scoring candidates. Later fine-tuning starts with the final budget. The additive attention bias provides gradients to selected scores, but not to discrete Top-$k$ indices.

\subsubsection{Selective Geo-aware Cross-Attention}

To fuse the GTR candidates with regional features, we apply a cross-attention before each regional block. Regional features serve as queries, while the candidates constructed in Section~\ref{sec:global_token_router} provide keys and values. GaPE encodes their geographical relationships, and the router scores provide a subregion-specific relevance bias.

Let $X_R^{(n)} \in \mathbb{R}^{N_R \times d}$ and $X_G^{(n)} \in \mathbb{R}^{N_G \times d}$ denote the regional and global features at the input of the $n$-th block. For attention head $a$, let $q_{i,a}^{(n)}$ denote the query of regional token $i\in\mathcal{I}_r$, and let $k_{j,a}^{(n)}$ and $v_{j,a}^{(n)}$ denote the key and value of candidate token $j\in\mathcal{S}_r$. GaPE is applied according to their geographical coordinates:
\begin{equation}
\tilde q_{i,a}^{(n)}
=\mathcal{G}(\lambda_i,\phi_i)q_{i,a}^{(n)},
\qquad
\tilde k_{j,a}^{(n)}
=\mathcal{G}(\lambda_j,\phi_j)k_{j,a}^{(n)}.
\end{equation}
The resulting selective cross-attention is
\begin{equation}
E_{i,a}^{(n)}
=\sum_{j\in\mathcal{S}_r}
\operatorname{Softmax}_{j\in\mathcal{S}_r}\!\left(
\frac{(\tilde q_{i,a}^{(n)})^\top\tilde k_{j,a}^{(n)}}{\sqrt{d_h}}
+s_{rj}^{(n)}
\right)v_{j,a}^{(n)},
\qquad i\in\mathcal{I}_r,
\end{equation}
where $d_h$ is the attention-head dimension. The candidate set and score bias are shared across heads, while each regional token retains its own query-dependent attention distribution. Concatenating the head outputs, applying an output projection $W_O^{(n)}$, and restoring the regional token order gives the residual update
\begin{equation}
\tilde{X}_{R,r}^{(n)}
=X_{R,r}^{(n)}
+\left[\operatorname{Concat}_{a}\bigl(E_{i,a}^{(n)}\bigr)\right]_{i\in\mathcal{I}_r}W_O^{(n)}.
\end{equation}
The enhanced regional features are then fed into the subsequent forecasting block. With $M=16$ subregions and $K=|\mathcal{S}_r|=224$ candidates per subregion, router scoring costs $O(MN_Gd_s)$ and fine attention costs $O(N_RKd)$, compared with $O(N_RN_Gd)$ for dense attention, excluding feature projections and pooling.

\subsection{Training Objective}

Regional--global fusion requires token representations from the two branches to be compatible. To help keep them in a shared latent space, we initialize the regional branch from the global backbone and use the same forecasting and zero-increment reconstruction objective for both. For branch $b\in\{G,R\}$,
\begin{equation}
\mathcal{L}^{b}=(1-\eta_{\mathrm{rec}})\mathcal{L}^{b}_{\mathrm{pred}}+\eta_{\mathrm{rec}}\mathcal{L}^{b}_{\mathrm{rec}},
\label{eq:training_objective}
\end{equation}
where $\mathcal{L}^{b}_{\mathrm{pred}}$ measures forecast-increment error and $\mathcal{L}^{b}_{\mathrm{rec}}$ encourages a zero increment when the forecasting blocks are bypassed. The coefficient $\eta_{\mathrm{rec}}$ balances the two terms; details are given in Appendix~\ref{app:regional_training}. We apply this objective across three training stages:

\textbf{Stage 1: Global Pre-training.}
We first train the global backbone on coarse-resolution data for single-step weather-increment prediction at the base forecast intervals (Section~\ref{sec:global_pretraining}), optimizing $\mathcal{L}^{G}$. Its weights initialize the regional branch in Stage 2.

\textbf{Stage 2: Regional Training.}
Then, we freeze the pretrained global branch and train the regional branch and fusion modules for single-step high-resolution prediction, optimizing $\mathcal{L}^{R}$. The global branch supplies background features for regional fusion at each forecasting block. Regional inputs follow the full-shot, few-shot, or zero-shot sampling scheme in Section~\ref{sec:regional_forecasting}.

\textbf{Stage 3: Two-Step Fine-tuning.}
Finally, we unfreeze the global branch and unroll both branches for two autoregressive steps, feeding their first predictions into the second step. We jointly update both branches and the fusion modules by optimizing their objectives over both steps, exposing the model to errors in its own forecasts.

The full training procedure is given in Algorithm~\ref{alg:three_stage_training}.

\begin{table}[t]
\centering
\caption{Overall prediction performance comparison. 
The best and second-best results are highlighted in \textbf{bold} and \underline{underline}, respectively.}
\resizebox{\textwidth}{!}{%
\begin{tabular}{cc||cc|cc|cc|cc||cc}
\hline\hline
\multicolumn{2}{c||}{\textbf{Methods}}
& \multicolumn{2}{c|}{\textbf{Pangu}}
& \multicolumn{2}{c|}{\textbf{Stormer}}
& \multicolumn{2}{c|}{\textbf{OneForecast}}
& \multicolumn{2}{c||}{\textbf{STCast}}
& \multicolumn{2}{c}{\textbf{ARGO}} \\
\hline
Variable & Lead Time
& RMSE$\downarrow$ & ACC$\uparrow$
& RMSE$\downarrow$ & ACC$\uparrow$
& RMSE$\downarrow$ & ACC$\uparrow$
& RMSE$\downarrow$ & ACC$\uparrow$
& RMSE$\downarrow$ & ACC$\uparrow$ \\
\hline\hline
\multirow{4}{*}{T2m}
& 1-day  & 1.45 & 0.88 & \underline{1.30} & \underline{0.91} & 1.73 & 0.84 & 1.32 & \underline{0.91} & \textbf{1.02} & \textbf{0.94} \\
& 4-day  & 3.34 & 0.41 & 3.30 & 0.43 & \underline{2.53} & \underline{0.70} & 2.70 & 0.63 & \textbf{1.77} & \textbf{0.83} \\
& 7-day  & 4.30 & 0.20 & 4.04 & 0.22 & \underline{3.31} & \underline{0.51} & 3.35 & 0.44 & \textbf{2.59} & \textbf{0.63} \\
& 10-day & 4.75 & 0.15 & 4.34 & 0.14 & 4.12 & \underline{0.29} & \underline{3.87} & \underline{0.29} & \textbf{3.21} & \textbf{0.42} \\
\hline
\multirow{4}{*}{U10}
& 1-day  & 1.60 & 0.86 & 1.43 & 0.89 & 1.35 & 0.90 & \underline{1.33} & \underline{0.91} & \textbf{1.03} & \textbf{0.94} \\
& 4-day  & 3.48 & 0.27 & 3.48 & 0.27 & \underline{2.26} & \underline{0.72} & 3.11 & 0.47 & \textbf{2.07} & \textbf{0.76} \\
& 7-day  & 4.00 & 0.08 & 3.79 & 0.08 & \underline{3.25} & \underline{0.44} & 3.74 & 0.27 & \textbf{3.00} & \textbf{0.48} \\
& 10-day & 4.16 & 0.06 & \underline{3.88} & 0.03 & 3.93 & \underline{0.23} & 4.06 & 0.16 & \textbf{3.43} & \textbf{0.27} \\
\hline
\multirow{4}{*}{V10}
& 1-day  & 1.61 & 0.86 & 1.46 & 0.89 & 1.39 & 0.90 & \underline{1.33} & \underline{0.91} & \textbf{1.05} & \textbf{0.94} \\
& 4-day  & 3.65 & 0.25 & 3.64 & 0.25 & \underline{2.34} & \underline{0.72} & 3.14 & 0.49 & \textbf{2.11} & \textbf{0.76} \\
& 7-day  & 4.19 & 0.05 & 3.96 & 0.03 & \underline{3.39} & \underline{0.43} & 3.82 & 0.27 & \textbf{3.10} & \textbf{0.47} \\
& 10-day & 4.41 & 0.02 & \underline{3.95} & 0.01 & 4.10 & \underline{0.20} & 4.25 & 0.13 & \textbf{3.54} & \textbf{0.26} \\
\hline
\multirow{4}{*}{MSLP}
& 1-day  & 227.39 & 0.91 & 207.83 & 0.93 & \underline{104.27} & \underline{0.98} & 154.19 & 0.96 & \textbf{73.18} & \textbf{0.99} \\
& 4-day  & 624.87 & 0.31 & 620.01 & 0.32 & \underline{265.01} & \underline{0.88} & 428.26 & 0.68 & \textbf{230.54} & \textbf{0.91} \\
& 7-day  & 768.57 & 0.03 & 701.66 & 0.06 & \underline{476.93} & \underline{0.65} & 572.91 & 0.43 & \textbf{442.22} & \textbf{0.66} \\
& 10-day & 805.07 & 0.00 & 714.08 & 0.00 & \underline{657.73} & \underline{0.38} & 663.30 & 0.27 & \textbf{564.75} & \textbf{0.42} \\
\hline
\multirow{4}{*}{Z500}
& 1-day  & 213.55 & 0.94 & 194.80 & 0.95 & \underline{75.80} & \underline{0.99} & 140.33 & 0.98 & \textbf{60.66} & \textbf{1.00} \\
& 4-day  & 658.60 & 0.45 & 677.99 & 0.44 & \underline{257.16} & \underline{0.92} & 456.51 & 0.74 & \textbf{236.76} & \textbf{0.93} \\
& 7-day  & 798.38 & 0.22 & 800.20 & 0.23 & \underline{496.50} & \underline{0.71} & 599.86 & 0.56 & \textbf{462.51} & \textbf{0.73} \\
& 10-day & 849.66 & 0.17 & 827.11 & 0.17 & \underline{715.83} & \underline{0.44} & 719.86 & 0.38 & \textbf{622.50} & \textbf{0.48} \\
\hline
\multirow{4}{*}{T850}
& 1-day  & 1.38 & 0.92 & 1.22 & 0.94 & 1.07 & 0.95 & \underline{1.05} & \underline{0.96} & \textbf{0.77} & \textbf{0.98} \\
& 4-day  & 4.03 & 0.39 & 4.01 & 0.39 & \underline{1.94} & \underline{0.85} & 2.98 & 0.66 & \textbf{1.71} & \textbf{0.88} \\
& 7-day  & 5.26 & 0.14 & 4.87 & 0.15 & \underline{3.16} & \underline{0.63} & 3.84 & 0.44 & \textbf{2.84} & \textbf{0.67} \\
& 10-day & 5.79 & 0.10 & 5.13 & 0.08 & \underline{4.30} & \underline{0.35} & 4.50 & 0.27 & \textbf{3.71} & \textbf{0.41} \\
\hline
\multirow{4}{*}{Aggregate}
& 1-day  & 49.25 & 0.87 & 45.37 & 0.89 & \underline{20.01} & \underline{0.93} & 33.04 & 0.91 & \textbf{16.01} & \textbf{0.95} \\
& 4-day  & 147.60 & 0.35 & 150.37 & 0.34 & \underline{59.23} & \underline{0.80} & 100.62 & 0.61 & \textbf{52.77} & \textbf{0.82} \\
& 7-day  & 180.56 & 0.15 & 177.96 & 0.15 & \underline{108.70} & \underline{0.59} & 132.28 & 0.43 & \textbf{99.70} & \textbf{0.62} \\
& 10-day & 192.87 & 0.09 & 185.41 & 0.09 & \underline{156.24} & \underline{0.36} & 157.41 & 0.29 & \textbf{135.76} & \textbf{0.40} \\
\hline\hline
\end{tabular}
}
\label{table1}
\end{table}

\section{Experiments}

\subsection{Experiment Settings}

\textbf{Datasets.} We use ERA5 data from WeatherBench2 at 6-hour intervals, with global and regional resolutions of $1.5^\circ$ ($121 \times 240$) and $0.25^\circ$ ($721 \times 1440$), respectively. Both inputs contain five atmospheric variables (Z, Q, T, U, and V) at 13 pressure levels (50, 100, 150, 200, 250, 300, 400, 500, 600, 700, 850, 925, and 1000 hPa) and four surface variables (T2m, U10, V10, and MSLP), with seven auxiliary channels included only in the regional input (land--sea mask, surface geopotential, latitude, longitude, local time of day, year progress, and top-of-atmosphere incident solar radiation). We use 2010--2018 for training, 2019 for validation, and 2020 for testing, and report results on T2m, U10, V10, MSLP, Z500, T850 and Aggregate (average over all values).

\textbf{Sampling Settings.} We compare three regional training settings. ARGO (full-shot) uses a fixed East Asian domain ($25.25^\circ$--$59.75^\circ$N, $102.75^\circ$--$149.75^\circ$E), whereas ARGO few-shot samples regions randomly without excluding East Asia. ARGO zero-shot excludes East Asia from regional training and is evaluated there without target-region fine-tuning; the coarse global background still covers the entire globe. At evaluation, all three variants receive the same high-resolution East Asian initial state and coarse-resolution global initial state.

\textbf{Baselines.} We evaluate ARGO against baselines from two categories: 1) Graph Neural Network-based Methods: OneForecast~\citep{oneforecast}. 2) Transformer-based Methods: Pangu-Weather~\citep{panguweather}, Stormer~\citep{stormer}, and STCast~\citep{stcast}. Since Pangu-Weather and Stormer do not include a regional--global interaction module, we train them directly on the high-resolution regional data.

\textbf{Evaluation Metrics.} We evaluate de-normalized predictions at each lead time separately using latitude-weighted root mean squared error (RMSE) and anomaly correlation coefficient (ACC). Lower RMSE and higher ACC indicate better performance; detailed definitions are provided in Appendix~\ref{app:metrics}.

\subsection{Performance Comparison}

\textbf{Overall Performance.} Table~\ref{table1} compares ARGO with baseline models across six meteorological variables at lead times of 1, 4, 7, and 10 days. ARGO achieves the lowest RMSE across all evaluated variables and lead times, while matching or exceeding the ACC of all baselines. At the 4-day lead time, ARGO reduces aggregate RMSE from 59.23 for the strongest baseline, OneForecast, to 52.77 (a 10.9\% reduction), while improving aggregate ACC from 0.80 to 0.82.

\textbf{Generalization Ability.} Table~\ref{table2} evaluates ARGO on East Asia under few-shot and zero-shot regional training. Although East Asia is excluded from zero-shot regional training, its aggregate RMSE is at most 4.1\% higher than few-shot across the five lead times, with ACC differing by at most 0.01. At 7 days, zero-shot achieves an RMSE of 102.70 and an ACC of 0.60, compared with 108.70 and 0.59 for the strongest baseline, OneForecast. These results show that ARGO retains forecasting accuracy on a held-out region without target-region fine-tuning. Detailed few-shot and zero-shot results for each variable are provided in Table~\ref{table4}. \Revision{To further evaluate regional flexibility, we apply the same few-shot checkpoint to four additional regions with different geographical locations and window sizes, without target-specific fine-tuning. Appendix~\ref{app:multi_region_evaluation} reports aggregate RMSE and ACC for each region, with East Asia included as a reference.}

\Revision{Tables~\ref{table1} and~\ref{table2} suggest three observations: 1) Regional-only Pangu-Weather and Stormer fall further behind at longer lead times, highlighting the value of global context. 2) OneForecast outperforms STCast from one day onward, but both trail ARGO, emphasizing the importance of effective regional--global fusion. 3) ARGO few-shot and zero-shot remain close despite excluding East Asia from zero-shot regional training, supporting transfer beyond a fixed domain.}

\begin{table}[t]
\centering
\caption{Cross-region generalization performance comparison of aggregated RMSE and ACC.}
\resizebox{\textwidth}{!}{%
\begin{tabular}{c||cc|cc|cc|cc|cc}
\hline\hline
\multirow{2}{*}{\textbf{Model}}
& \multicolumn{2}{c|}{\textbf{6-hour}}
& \multicolumn{2}{c|}{\textbf{1-day}}
& \multicolumn{2}{c|}{\textbf{3-day}}
& \multicolumn{2}{c|}{\textbf{5-day}}
& \multicolumn{2}{c}{\textbf{7-day}} \\
\cline{2-11}
& RMSE$\downarrow$ & ACC$\uparrow$
& RMSE$\downarrow$ & ACC$\uparrow$
& RMSE$\downarrow$ & ACC$\uparrow$
& RMSE$\downarrow$ & ACC$\uparrow$
& RMSE$\downarrow$ & ACC$\uparrow$ \\
\hline\hline
OneForecast
& 12.32 & \underline{0.96}
& 20.01 & \underline{0.93}
& 44.80 & \textbf{0.86}
& 74.81 & \underline{0.74}
& 108.70 & 0.59 \\
STCast
& 11.21 & \textbf{0.97}
& 33.04 & 0.91
& 84.23 & \underline{0.69}
& 112.09 & 0.54
& 132.28 & 0.43 \\
ARGO few-shot
& \textbf{9.58} & \textbf{0.97}
& \textbf{17.01} & \textbf{0.94}
& \textbf{40.16} & \textbf{0.86}
& \textbf{69.84} & \textbf{0.75}
& \textbf{102.18} & \textbf{0.61} \\
ARGO zero-shot
& \underline{9.89} & \textbf{0.97}
& \underline{17.60} & \textbf{0.94}
& \underline{41.78} & \textbf{0.86}
& \underline{71.53} & \underline{0.74}
& \underline{102.70} & \underline{0.60} \\
\hline\hline
\end{tabular}}
\label{table2}
\end{table}

\subsection{Ablation Studies}

\Revision{\textbf{Effect of positional encoding.} Table~\ref{tab:component_ablation} compares GaPE with RoPE and with no positional encoding in cross-attention. GaPE lowers 72-hour RMSE for all four variables relative to both variants. RoPE does not enforce longitude periodicity, so the longitude seam can disrupt positional relationships between geographically close tokens. The variant without positional encoding remains competitive, plausibly because GTR retains nearby global tokens based on spherical distance.}

\Revision{\textbf{Effect of GTR.} Table~\ref{tab:module_ablation} shows comparable accuracy with and without GTR, while Table~\ref{tab:component_ablation} favors the default configuration over both alternatives. With the $2\times2$ layout, coarser pooling would obscure location-specific needs, while fewer candidates would exclude useful information. The $8\times8$ layout provides less spatial context for routing and admits more lower-ranked candidates.}

\Revision{\textbf{Effect of auxiliary alignment loss.} The auxiliary loss reduces 72-hour RMSE by 2.7\%--6.2\% across all four variables (Table~\ref{tab:component_ablation}), supporting the benefit of a shared reconstruction constraint intended to encourage compatible regional--global representations.}

\Revision{\textbf{Effect of multi-step fine-tuning.} Both horizons improve RMSE, but four steps offer no consistent advantage over two (Table~\ref{tab:finetuning_horizon}). Training on model-generated states helps the model adapt to accumulated prediction errors, with two steps capturing most of the observed benefit. This benefit is consistent with the use of multi-step fine-tuning in global weather forecasting, including Stormer~\citep{stormer} and GraphCast~\citep{graphcast}.}

\begin{table}[h]
\centering
\caption{Effect of GTR, GaPE and two-step fine-tuning.}
\resizebox{0.88\textwidth}{!}{
\begin{tabular}{c||cc|cc|cc|cc}
\hline\hline
\multirow{2}{*}{\textbf{Model}}
& \multicolumn{2}{|c|}{\textbf{T2m (72 h)}}
& \multicolumn{2}{c|}{\textbf{U10 (72 h)}}
& \multicolumn{2}{c|}{\textbf{MSLP (72 h)}}
& \multicolumn{2}{c}{\textbf{Z500 (72 h)}} \\
\cline{2-9}
& RMSE$\downarrow$ & ACC$\uparrow$
& RMSE$\downarrow$ & ACC$\uparrow$
& RMSE$\downarrow$ & ACC$\uparrow$
& RMSE$\downarrow$ & ACC$\uparrow$ \\
\hline\hline
w/o GTR
& 1.63 & 0.85
& \textbf{1.81} & 0.81
& 174.89 & 0.93
& 169.45 & \textbf{0.96} \\
w SAA
& 1.69 & 0.84
& 1.88 & 0.80
& 182.75 & 0.94
& 175.07 & \textbf{0.96} \\
w/o two-step fine-tuning
& 1.64 & 0.85
& 1.83 & 0.81
& 178.20 & \textbf{0.95}
& 175.12 & \textbf{0.96} \\
ARGO few-shot
& \textbf{1.61} & \textbf{0.86}
& \textbf{1.81} & \textbf{0.82}
& \textbf{174.70} & \textbf{0.95}
& \textbf{169.18} & \textbf{0.96} \\
\hline\hline
\end{tabular}}
\label{tab:module_ablation}
\end{table}

\begin{table}[h]
\centering
\caption{\Revision{Effect of positional encoding, GTR configuration, and the auxiliary alignment loss. All variants are evaluated without multi-step fine-tuning.}}
\label{tab:component_ablation} 
\resizebox{0.88\textwidth}{!}{\begin{threeparttable}\begin{tabular}{c||cc|cc|cc|cc}
\hline\hline
\multirow{2}{*}{\textbf{Configuration}}
& \multicolumn{2}{c|}{\textbf{T2m (72 h)}}
& \multicolumn{2}{c|}{\textbf{U10 (72 h)}}
& \multicolumn{2}{c|}{\textbf{MSLP (72 h)}}
& \multicolumn{2}{c}{\textbf{Z500 (72 h)}} \\
\cline{2-9}
& RMSE$\downarrow$ & ACC$\uparrow$
& RMSE$\downarrow$ & ACC$\uparrow$
& RMSE$\downarrow$ & ACC$\uparrow$
& RMSE$\downarrow$ & ACC$\uparrow$ \\
\hline\hline
ARGO (w/o multi-step fine-tuning) & \textbf{1.64} & \textbf{0.85} & \textbf{1.83} & \textbf{0.81} & \textbf{178.20} & \textbf{0.95} & \textbf{175.12} & \textbf{0.96} \\
w RoPE & 1.74 & \underline{0.84} & 1.93 & 0.79 & 187.26 & \underline{0.94} & 183.76 & \textbf{0.96} \\
w/o positional encoding & 1.67 & \textbf{0.85} & \underline{1.86} & \textbf{0.81} & 180.78 & \textbf{0.95} & \underline{176.16} & \textbf{0.96} \\
GTR (32, 64, 16, $2\times2$) & 1.74 & \underline{0.84} & 1.96 & 0.79 & 185.51 & \underline{0.94} & 181.79 & \textbf{0.96} \\
GTR (128, 256, 64, $8\times8$) & 1.76 & \underline{0.84} & 1.98 & 0.78 & 187.27 & \underline{0.94} & 181.97 & \textbf{0.96} \\
w/o auxiliary alignment loss & 1.73 & \underline{0.84} & 1.95 & 0.79 & 184.86 & \underline{0.94} & 180.03 & \textbf{0.96} \\
\hline\hline
\end{tabular}\begin{tablenotes}[flushleft]\footnotesize\item[] \textit{Note:} GTR configuration: (nearby tokens, remote tokens, background tokens, subregion layout).\end{tablenotes}\end{threeparttable}}
\end{table}

\begin{table}[h]
\centering
\caption{\Revision{Effect of the multi-step fine-tuning.}}
\label{tab:finetuning_horizon}
\resizebox{0.88\textwidth}{!}{%
\begin{tabular}{c||cc|cc|cc|cc}
\hline\hline
\multirow{2}{*}{\textbf{Configuration}}
& \multicolumn{2}{c|}{\textbf{T2m (72 h)}}
& \multicolumn{2}{c|}{\textbf{U10 (72 h)}}
& \multicolumn{2}{c|}{\textbf{MSLP (72 h)}}
& \multicolumn{2}{c}{\textbf{Z500 (72 h)}} \\
\cline{2-9}
& RMSE$\downarrow$ & ACC$\uparrow$
& RMSE$\downarrow$ & ACC$\uparrow$
& RMSE$\downarrow$ & ACC$\uparrow$
& RMSE$\downarrow$ & ACC$\uparrow$ \\
\hline\hline
w/o multi-step fine-tuning & 1.64 & \underline{0.85} & 1.83 & \underline{0.81} & 178.20 & \textbf{0.95} & 175.12 & \textbf{0.96} \\
ARGO (w two-step fine-tuning) & \underline{1.61} & \textbf{0.86} & \underline{1.81} & \textbf{0.82} & \textbf{174.70} & \textbf{0.95} & \textbf{169.18} & \textbf{0.96} \\
w four-step fine-tuning & \textbf{1.59} & \textbf{0.86} & \textbf{1.80} & \underline{0.81} & \underline{175.49} & \textbf{0.95} & \underline{169.41} & \textbf{0.96} \\
\hline\hline
\end{tabular}}
\end{table}

\subsection{Case Studies}

\subsubsection{\Revision{Typhoon Track Forecasting}}

\begin{figure}[h]
\centering
\begin{subfigure}[h]{0.24\textwidth}
    \centering
    \includegraphics[width=\linewidth]{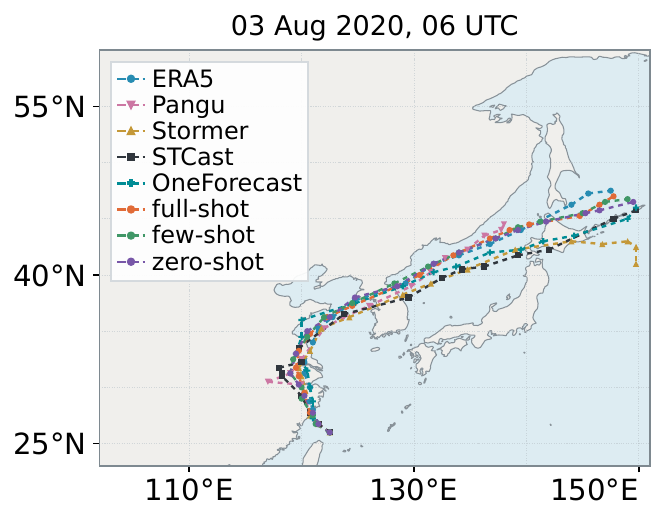}
    \caption{Hagupit (2020.08)}
    \label{fig:hagupit_case}
\end{subfigure}\hfill%
\begin{subfigure}[h]{0.24\textwidth}
    \centering
    \includegraphics[width=\linewidth]{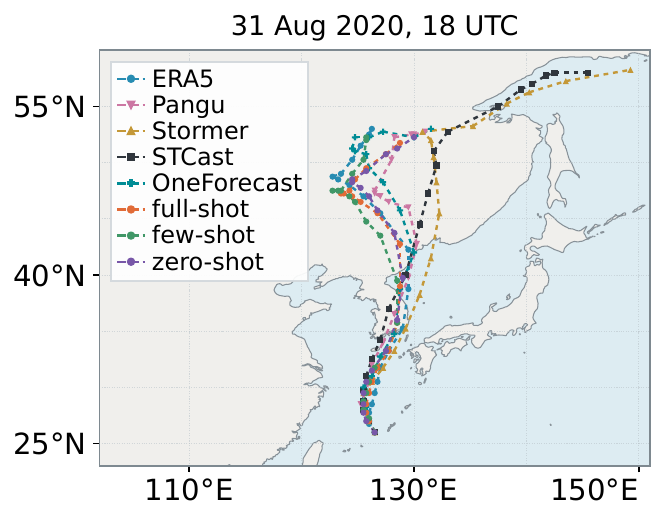}
    \caption{Maysak (2020.08)}
    \label{fig:maysak_case}
\end{subfigure}\hfill%
\begin{subfigure}[h]{0.24\textwidth}
    \centering
    \includegraphics[width=\linewidth]{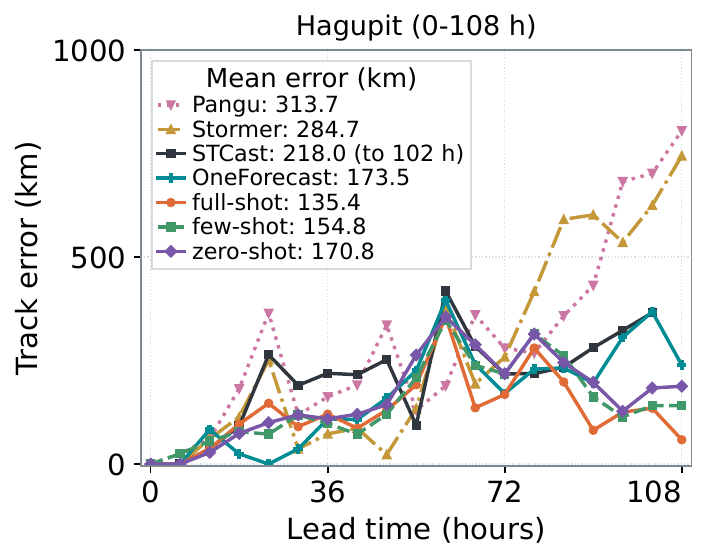}
    \caption{Hagupit track error}
    \label{fig:hagupit_track_errors}
\end{subfigure}\hfill%
\begin{subfigure}[h]{0.24\textwidth}
    \centering
    \includegraphics[width=\linewidth]{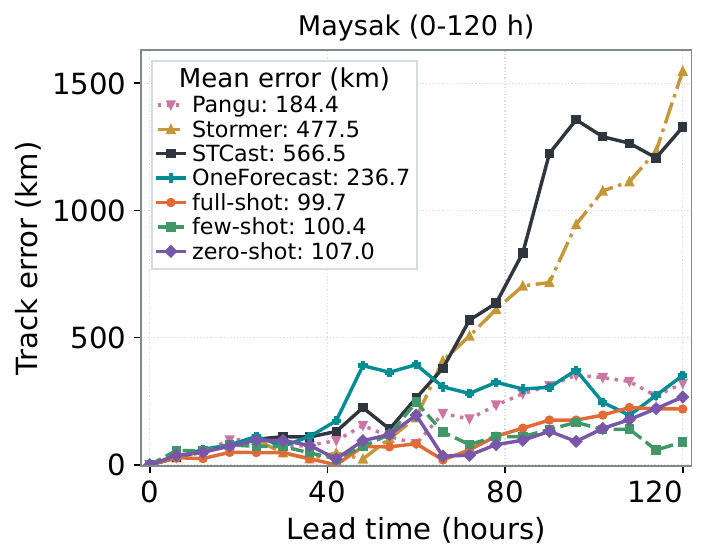}
    \caption{Maysak track error}
    \label{fig:maysak_track_errors}
\end{subfigure}
\caption{\Revision{Typhoon tracks and errors over East Asia. (a,b) Hagupit (108 h) and Maysak (120 h) trajectories at 6-hour intervals. (c,d) Corresponding track errors relative to ERA5; legends report mean errors over each extracted track.}}
\label{fig:typhoon_case_studies}
\vspace{-8pt}
\end{figure}

Extreme weather events such as typhoons threaten human lives and cause substantial socioeconomic disruption~\citep{young2024mortality,newman2023costs}. We examine two representative typhoons in 2020, Hagupit~\citep{shu2023hagupit} and Maysak~\citep{yang2025seaspray}, to assess ARGO's ability to capture the evolution of regional weather systems. Figure~\ref{fig:typhoon_case_studies} compares predicted trajectories with ERA5-derived reference tracks. All models use fixed 6-hour autoregression in these cases.

As shown in Figure~\ref{fig:typhoon_case_studies}(a,b), the ARGO variants follow both storms' northward motion and subsequent turns, while several baselines drift away at later lead times. The error curves in Figure~\ref{fig:typhoon_case_studies}(c,d) show broadly comparable short-range performance but clearer separation as the forecast extends. For Hagupit, OneForecast remains competitive, yet ARGO full-shot reduces the mean 6--108-hour track error from 173.5 to 135.4 km; few-shot and zero-shot achieve 154.8 and 170.8 km, respectively. For Maysak, all three ARGO variants achieve mean 6--120-hour errors of 99.7--107.0 km, compared with 184.4 km for the next-best Pangu-Weather. These cases illustrate that ARGO retains useful track-forecasting skill across distinct storm paths, including when East Asia is excluded from regional training.

\subsubsection{\Revision{GTR Case Studies}}
\begin{figure}[h]\centering
\includegraphics[width=\linewidth]{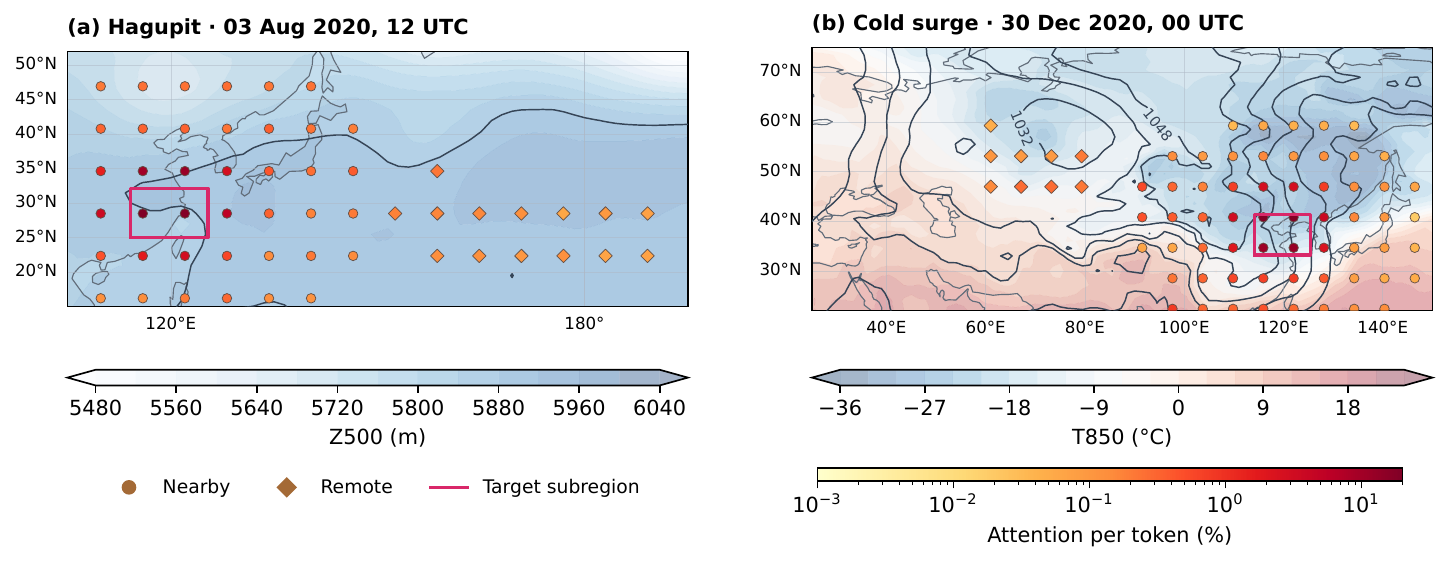}\caption{\Revision{GTR token selection overlaid on ERA5 circulation fields for (a) Typhoon Hagupit and (b) an East Asian cold surge. The shading shows 500 hPa geopotential height in (a) and 850 hPa temperature in (b).}}
\label{fig:gtr_case_studies}
\vspace{-8pt}
\end{figure}

\Revision{To interpret the global information used in the forecasts above, we examine GTR's remote selections for Hagupit and an East Asian cold surge under contrasting circulation patterns. Figure~\ref{fig:gtr_case_studies} overlays the selected tokens on ERA5 circulation fields.}

\Revision{For Hagupit (3 August 2020, 12 UTC), GTR selects remote tokens along the southern flank of the western North Pacific subtropical ridge. The 500 hPa height gradient there is consistent with midlevel easterlies. Because tropical cyclones are steered by the surrounding large-scale flow, sampling the ridge flank gives the model information about part of the circulation that can influence the storm's motion.}

\Revision{For the cold surge (30 December 2020, 00 UTC), GTR selects remote tokens near the upstream surface high over western Siberia and adjacent Central Asia. Northerly flow on the eastern side of this high can carry cold air toward East Asia across the 850 hPa temperature gradient. The selected locations thus provide information about the upstream pressure system that helps organize cold-air transport into the target region.}

\vspace{-6pt}
\section{Conclusion}

\Revision{We present ARGO, a regional--global framework for high-resolution forecasting over arbitrary target regions. ARGO couples a coarse-resolution global backbone with geo-aware regional--global fusion. Geo-aware Position Encoding (GaPE) encodes geographical relationships directly from longitude and latitude, accommodating changes in target regions. The Global Token Router (GTR) combines nearby, dynamically selected remote, and pooled background tokens to reduce cross-attention cost while preserving fine-grained interactions. ERA5 experiments demonstrate competitive forecasting performance in the few-shot setting. Future work will examine robustness across more diverse regions and spatial resolutions and improve the prediction of localized extreme weather events.}

\subsection*{AI use statement}

In this work, we have not used generative AI tools for “generate synthetic data sets, help develop theoretical models or conceptual frameworks, formulate mathematical claims, provide critical ingredients for proving mathematical claims, assist in the writing of proofs, propose or refine hypotheses, design or provide feedback on research  methodology or experiments, implement methods, assist with translation, clean and reformat dataset, support qualitative and thematic data analysis, interpret results”. We take responsibility for the final content of this work, including text, claims or artifacts.

\bibliography{iclr2027_conference}
\bibliographystyle{iclr2027_conference}

\newpage
\appendix
\section*{Appendix}

\section{Notation}

\begin{table}[htbp]
\centering
\caption{Summary of the main notations used in the paper.}
\label{tab:notation}
\small
\renewcommand{\arraystretch}{1.08}
\begin{tabular}{p{0.20\textwidth}p{0.72\textwidth}}
\toprule
\textbf{Symbol} & \textbf{Description} \\
\midrule
$\delta$ & Base forecast interval. \\
$c,\,C$ & Numbers of regional and global input channels, respectively. \\
$h,\,w$ and $H,\,W$ & Regional and global spatial grid sizes, respectively. \\
$R_t,\,G_t$ & Regional and global weather states at time $t$, in $\mathbb{R}^{c\times h\times w}$ and $\mathbb{R}^{C\times H\times W}$. \\
$f,\,g$ & Regional and global forecasting models, respectively. \\
$P,\,d,\,d_s,\,d_h$ & Patch size, token dimension, router dimension, and attention-head dimension. \\
$N,\,n,\,\Phi^{(n)}$ & Number of forecasting blocks, block index, and the mapping of the $n$-th block. \\
$\lambda_i,\,\phi_i$ & Longitude and latitude of token $i$. \\
$\mathcal{R}_\theta$ & Rotation matrix of the one-dimensional GaPE at angle $\theta$. \\
$\mathcal{G}(\lambda,\phi)$ & Two-dimensional GaPE transformation at coordinate $(\lambda,\phi)$. \\
$X_R^{(n)},\,X_G^{(n)}$ & Regional and global token representations at forecasting block $n$. \\
$x_{R,i},\,x_{G,j}$ & Individual regional and global token features. \\
$\mathcal{I}_r,\,\bar{x}_{R,r}$ & Token set and pooled feature representation of regional subregion $r$. \\
$s_{rj}$ & Routing score between regional subregion $r$ and global token $j$. \\
$K_n,\,K_f$ & Numbers of retained nearby and dynamically selected remote tokens. \\
$\mathcal{N}_r,\,\mathcal{F}_r,\,\mathcal{B}$ & Nearby, dynamically selected remote, and pooled global background token sets. \\
$\mathcal{S}_r$ & Candidate set used by subregion $r$ for cross-attention, $\mathcal{S}_r=\mathcal{N}_r\cup\mathcal{F}_r\cup\mathcal{B}$. \\
$N_R,\,N_G,\,M,\,K$ & Numbers of regional tokens, global tokens, subregions, and candidates per subregion. \\
\bottomrule
\end{tabular}
\end{table}

\section{Backbone and Regional Training Details}

\subsection{Global Forecasting Backbone}
\label{app:backbone}

\subsubsection{Weather Tokenization and Lead-Time Conditioning}
Given a global field $G_t$ or a regional field $R_t$, we partition it into non-overlapping $P\times P$ patches. Each patch is flattened and linearly projected into a $d$-dimensional token, producing spatial token grids for the two domains. This maps fields with different spatial extents into the representation used by the forecasting blocks while preserving their spatial arrangement. The forecast interval $\delta\in\{6\mathrm{h},12\mathrm{h},24\mathrm{h}\}$ is encoded as an embedding $e_\delta$ and injected into each block, allowing the same backbone to predict increments over different lead times.

\subsubsection{Forecasting Blocks and Global Pre-training}
The resulting weather tokens and lead-time embedding are then processed by alternating standard ViT and window-based Transformer blocks, which model large-scale atmospheric dependencies and finer local structures, respectively. If $X^{(n)}$ is the input to block $n$, its update is
\begin{equation}
X^{(n+1)}=\Phi^{(n)}(X^{(n)},e_\delta),
\end{equation}
where $\Phi^{(n)}$ is either a standard ViT or a window-based Transformer block under lead-time conditioning. After $N$ blocks, a linear head maps the latent representation to a meteorological increment. The backbone is first trained on coarse global fields; its learned weights initialize the regional branch.

\subsection{\Revision{Geo-aware Position Encoding (GaPE)}}
\label{app:gape_details}
\Revision{
We derive GaPE from the circular structure of longitude. For two positions at angles $\alpha$ and $\beta$, their positional similarity should be maximal when they coincide, decrease as their shortest angular separation grows, reach its minimum at $180^\circ$, and remain unchanged after a full revolution. The kernel $1+\cos(\alpha-\beta)$ satisfies these requirements. By the cosine difference identity, it has the following three-dimensional feature representation:
\begin{equation}
p_\alpha^\top p_\beta
=1+\cos\alpha\cos\beta+\sin\alpha\sin\beta
=1+\cos(\alpha-\beta),
\qquad p_\theta=(1,\cos\theta,\sin\theta)^\top.
\end{equation}
To turn this periodic feature map into a transformation of learned query and key vectors, consider a change of angle $\Delta\alpha$. The angle-addition formulas give
\begin{equation}
\begin{aligned}
p_{\alpha+\Delta\alpha}
&=(1,\cos(\alpha+\Delta\alpha),\sin(\alpha+\Delta\alpha))^\top\\
&=\begin{pmatrix}
1&0&0\\
0&\cos\Delta\alpha&-\sin\Delta\alpha\\
0&\sin\Delta\alpha&\cos\Delta\alpha
\end{pmatrix}p_\alpha
=\mathcal{R}_{\Delta\alpha}p_\alpha.
\end{aligned}
\end{equation}
Thus, $\mathcal{R}_\theta$ leaves the constant component unchanged and rotates the sine--cosine pair. As $\mathcal{R}_\alpha^\top\mathcal{R}_\beta=\mathcal{R}_{\beta-\alpha}$, applying these rotations to a regional query $q$ and global key $k$ yields
\begin{equation}
(\mathcal{R}_\alpha q)^\top(\mathcal{R}_\beta k)
=q^\top\mathcal{R}_{\beta-\alpha}k.
\end{equation}
The attention score therefore depends on both the learned content features and their relative angle. Since $\mathcal{R}_{\theta+2\pi}=\mathcal{R}_\theta$, longitudes on opposite sides of the wrap-around boundary remain close in this representation.}

\Revision{
For a head dimension $d_h$ divisible by six, we repeat the three-dimensional rotation in blocks and split the head equally between latitude $\phi$ and longitude $\lambda$. Applying $\kappa=d_h/6$ copies to each coordinate gives the two-dimensional transformation $\mathcal{G}(\lambda,\phi)$ in Section~\ref{sec:regional_forecasting}. Angles are expressed in radians. Because the same coordinate-based transformation is used for regional queries and global keys, the encoding does not depend on a fixed regional crop or token index.
}

\subsection{Regional Fine-tuning and Losses}
\label{app:regional_training}
During single-step regional training, the global branch supplies large-scale features while remaining frozen. At each layer, GTR constructs a candidate set for every regional subregion, and selective geo-aware cross-attention injects the selected global information before the regional forecasting block. In the subsequent two-step stage, both branches are unfrozen and their first predictions are fed back as the next inputs, exposing them to their own forecast errors.

Both global and regional training use the auxiliary zero-increment reconstruction loss. For branch $b\in\{G,R\}$, let $\hat{\Delta Y}^{b}$ and $\Delta Y^{b}$ be the predicted and target weather increments, and let $\hat{\Delta Y}^{b,(0)}$ be the increment produced by its encoder and prediction head without forecasting blocks. The terms in \Revision{Eq.~(\ref{eq:training_objective})} are
\begin{align}
\mathcal{L}^{b}_{\mathrm{pred}} &= \ell_b(\hat{\Delta Y}^{b},\Delta Y^{b}),\\
\mathcal{L}^{b}_{\mathrm{rec}} &= \ell_b(\hat{\Delta Y}^{b,(0)},0),
\end{align}
where $\ell_b$ is the latitude-weighted forecasting error on the corresponding grid. During two-step fine-tuning, the objectives for both branches are accumulated over both autoregressive steps. 

\section{Baseline Details}

\subsection{Stormer}
Stormer~\citep{stormer} is a global weather prediction model based on the Transformer architecture (derived from DiT). Its training process consists of two phases: initial pre-training via single-step prediction to establish short-term forecasting capabilities, followed by critical multi-step fine-tuning that focuses on 4-step and 8-step prediction performance (including ablation studies validating its significance). 
During inference, Stormer adopts an innovative composite prediction strategy, generating weather forecasts by averaging outputs across multiple time intervals, thereby substantially improving forecast stability and accuracy. For example, the results of three 24-hour, six 12-hour, and twelve 6-hour predictions are ensembled to produce the final 72h forecast.

\subsection{Pangu-Weather}
Pangu-Weather~\citep{panguweather} is a model specialized in global high-resolution weather prediction. Built upon a 3D Earth-Specific Transformer architecture—tailored to process the three-dimensional spatial  characteristics of Earth's meteorological data (longitude, latitude, altitude)—its core training strategy involves concurrently training three independent models. During inference, the system employs a greedy strategy for any target forecast horizon: it iteratively selects and utilizes the model with the largest available timestep (24h, 12h or 6h) to efficiently achieve long-term forecasting.

\subsection{OneForecast}
OneForecast~\citep{oneforecast} is a graph neural network framework designed to support both global and regional weather forecasting. It constructs a multi-scale graph based on multi-grid theory and increases the node density within the target region to represent fine-grained local structures while retaining the surrounding global context. Its adaptive messaging mechanism employs dynamic gating to integrate node and edge features during information propagation. For high-resolution regional forecasting, OneForecast further introduces a neural nested grid that couples the coarse global grid with a denser regional grid, reducing information loss near the regional boundary.

\subsection{STCast}
STCast~\citep{stcast} is a regional--global forecasting framework that combines Spatial-Aligned Attention (SAA) with a Temporal Mixture-of-Experts (TMoE). SAA initializes a learnable regional--global distribution using geographical distance and incorporates it into linear cross-attention, allowing the spatial alignment to be refined during training. TMoE introduces month-specific Gaussian priors to route atmospheric features to specialized experts, enabling the model to capture seasonal variations. Together, these modules integrate global spatial information with high-resolution regional dynamics while adapting the forecast to different temporal patterns.

\section{Metrics}  \label{app:metrics}
\subsection{Root Mean Squared Error (RMSE)}
For each forecast lead time, we calculate the latitude-weighted RMSE over all evaluation samples and variables as
\begin{equation}
\text{RMSE}
= \frac{1}{TV} \sum_{t=1}^{T}\sum_{v=1}^{V}
\sqrt{
\frac{1}{h\times w}
\sum_{i=1}^{h}\sum_{j=1}^{w}
L(i)\left(\hat{Y}_{t,v,i,j}-Y_{t,v,i,j}\right)^2
},
\end{equation}
where $T$ is the number of evaluation samples, $V$ is the number of evaluated variables, and $h\times w$ is the regional grid size. $L(i)$ denotes the normalized cosine-latitude weight at row $i$, while $\hat{Y}_{t,v,i,j}$ and $Y_{t,v,i,j}$ denote the prediction and ground truth, respectively.

\subsection{Anomaly Correlation Coefficient (ACC)}
Let $\hat{Y}_{t,v,i,j}'=\hat{Y}_{t,v,i,j}-\mu_{t,v,i,j}$ and $Y_{t,v,i,j}'=Y_{t,v,i,j}-\mu_{t,v,i,j}$ denote the predicted and ground-truth anomalies relative to climatology $\mu_{t,v,i,j}$. We compute the latitude-weighted spatial ACC separately for each sample and variable and then average the results:
\begin{equation}
\text{ACC}
=\frac{1}{TV}\sum_{t=1}^{T}\sum_{v=1}^{V}
\frac{
\displaystyle\sum_{i,j}L(i)\hat{Y}_{t,v,i,j}'Y_{t,v,i,j}'
}{
\displaystyle\sqrt{
\left(\sum_{i,j}L(i)\hat{Y}_{t,v,i,j}'{}^2\right)
\left(\sum_{i,j}L(i)Y_{t,v,i,j}'{}^2\right)
}
}.
\end{equation}
Higher ACC indicates better spatial agreement between the predicted and observed anomaly patterns.

\section{\Revision{Experimental Details}}

\subsection{Software and Hardware Environment}
All experiments are implemented using PyTorch 2.1.0 and PyTorch Lightning 2.2.1 on 8 NVIDIA GeForce RTX 4090 GPUs (24 GB each). We use full-precision training and the Distributed Data Parallel (DDP) strategy. The software environment includes CUDA 11.8 and Python 3.11, running on Ubuntu 22.04.

\subsection{Implementation Details}
\label{app:implementation}
\textbf{Stage 1: Global Pre-training.}
In ARGO, the patch size is set to $P=4$. The backbone comprises 16 Transformer blocks with a hidden dimension of 512, eight attention heads, an MLP ratio of 2, and a window size of $8\times8$. The forecasting interval satisfies $\delta\in\{6\mathrm{h},12\mathrm{h},24\mathrm{h}\}$. The global model optimizes $\mathcal{L}^{G}$ in \Revision{Eq.~(\ref{eq:training_objective})} with a batch size of 16 and an initial learning rate of $5\times10^{-4}$, which follows a cosine decay schedule after a five-epoch warm-up. We use AdamW with $\beta_1=0.9$, $\beta_2=0.95$, and a weight decay of $10^{-5}$, together with early stopping with a patience of 10 epochs.

\textbf{Stage 2: Regional Training.}
We initialize both forecasting branches from the Stage 1 checkpoint, freeze the global branch, and optimize the regional branch and fusion modules on the $0.25^\circ$ regional data using $\mathcal{L}^{R}$. Regional crops follow the full-shot, few-shot, or zero-shot sampling settings described in Section~\ref{sec:regional_forecasting}. The attention-head dimension of selective geo-aware cross-attention is set to $d_h=66$. GTR divides the regional grid into $M=16$ subregions arranged in a $4\times4$ layout and retains $K_n=64$ nearby, $K_f=128$ dynamically selected remote, and $|\mathcal{B}|=32$ pooled background global tokens for each subregion, giving $K=224$ candidates in total. After a five-epoch warm-up using all global tokens, the remote-token budget is progressively reduced to 512, 256, and 128. We use an effective batch size of 48, with learning rates of $5\times10^{-4}$ for router training and $10^{-5}$ for final fine-tuning.

\textbf{Stage 3: Two-Step Fine-tuning.}
Starting from the best checkpoint of Stage 2, we unroll both forecasting branches for two steps and feed their first predictions back as the inputs to the second step. The time-varying auxiliary fields are updated at each forecast time. We unfreeze the global branch and jointly optimize both branches and the fusion modules using the global and regional objectives at both steps. We use an effective batch size of 48 and a learning rate of $10^{-5}$ for up to 50 epochs, with a five-epoch warm-up and early stopping with a patience of 10 epochs.

\textbf{Inference.}
Following Stormer~\citep{stormer}, we independently generate predictions using each applicable base interval in $[6\mathrm{h},12\mathrm{h},24\mathrm{h}]$ and average the resulting forecasts. For example, a $72\mathrm{h}$ forecast averages the predictions obtained from twelve $6\mathrm{h}$ steps, six $12\mathrm{h}$ steps, and three $24\mathrm{h}$ steps.

\subsection{Three-stage Training Algorithm}
Algorithm~\ref{alg:three_stage_training} summarizes the training procedure of ARGO. We first learn transferable atmospheric dynamics from global data, adapt the pretrained backbone to single-step regional forecasting, and finally improve autoregressive robustness through two-step fine-tuning.

\begin{algorithm}[h]
\caption{Three-stage training procedure of ARGO}
\label{alg:three_stage_training}
\begingroup
\small
\renewcommand{\algorithmicrequire}{\textbf{Input:}}
\renewcommand{\algorithmicensure}{\textbf{Output:}}
\begin{algorithmic}[1]
\Require Global dataset $\mathcal{D}_G$, regional dataset $\mathcal{D}_R$, forecast intervals $\{6\mathrm{h},12\mathrm{h},24\mathrm{h}\}$
\Ensure Global parameters $\theta_G$, regional parameters $\theta_R$, and router parameters $\theta_S$

\Statex \textbf{Stage I: Global Forecasting Pre-training}
\State Initialize the global forecasting model $g_{\theta_G}$
\For{each global pre-training iteration}
    \State Sample $(G_t,G_{t+\delta})\sim\mathcal{D}_G$ and a forecast interval $\delta$
    \State $\hat{G}_{t+\delta}\gets G_t+g_{\theta_G}(G_t;\delta)$
    \State Update $\theta_G$ using the one-step global forecasting objective
\EndFor

\Statex \textbf{Stage II: Regional Single-step Training}
\State Initialize the regional model $\theta_R$ and router $\theta_S$; freeze $\theta_G$
\For{each regional single-step iteration}
    \State Sample $(R_t,G_t,R_{t+\delta})\sim\mathcal{D}_R$ and a forecast interval $\delta$
    \State $\{\mathcal{S}_r\}\gets\operatorname{GTR}_{\theta_S}(R_t,G_t)$
    \State Fuse the selected global tokens into regional features using GaPE cross-attention
    \State $\hat{R}_{t+\delta}\gets R_t+f_{\theta_R,\theta_S}(R_t,G_t;\delta)$
    \State Update $\theta_R$ and $\theta_S$ using $\mathcal{L}(\hat{R}_{t+\delta},R_{t+\delta})$
\EndFor

\Statex \textbf{Stage III: Regional Two-step Autoregressive Fine-tuning}
\State Initialize $\theta_R$ and $\theta_S$ from the best Stage-II checkpoint and unfreeze $\theta_G$
\For{each regional two-step iteration}
    \State Sample a forecast interval $\delta$ and paired regional and global trajectories at $t$, $t+\delta$, and $t+2\delta$ from $\mathcal{D}_R$
    \State $(\hat{R}^{(0)},\hat{G}^{(0)})\gets(R_t,G_t)$ and $\mathcal{L}_{\mathrm{2step}}\gets0$
    \For{$s=1,2$}
        \State Update the time-varying auxiliary fields to time $t+(s-1)\delta$
        \State $\{\mathcal{S}_r^{(s)}\}\gets\operatorname{GTR}_{\theta_S}(\hat{R}^{(s-1)},\hat{G}^{(s-1)})$
        \State $\hat{R}^{(s)}\gets\hat{R}^{(s-1)}+f_{\theta_R,\theta_S}(\hat{R}^{(s-1)},\hat{G}^{(s-1)};\delta)$
        \State $\hat{G}^{(s)}\gets\hat{G}^{(s-1)}+g_{\theta_G}(\hat{G}^{(s-1)};\delta)$
        \State Compute $\mathcal{L}^{R}_{s}$ and $\mathcal{L}^{G}_{s}$ from \Revision{Eq.~(\ref{eq:training_objective})} using targets at $t+s\delta$
        \State $\mathcal{L}_{\mathrm{2step}}\gets\mathcal{L}_{\mathrm{2step}}+\mathcal{L}^{R}_{s}+\mathcal{L}^{G}_{s}$
    \EndFor
    \State Update $\theta_G$, $\theta_R$, and $\theta_S$ using $\mathcal{L}_{\mathrm{2step}}$
\EndFor
\State \Return $\theta_G,\theta_R,\theta_S$
\end{algorithmic}
\endgroup
\end{algorithm}

\section{Visualization of Positional Similarity}

\begin{figure}[h]
\centering
\begin{subfigure}[b]{0.45\columnwidth}
    \includegraphics[width=\linewidth]{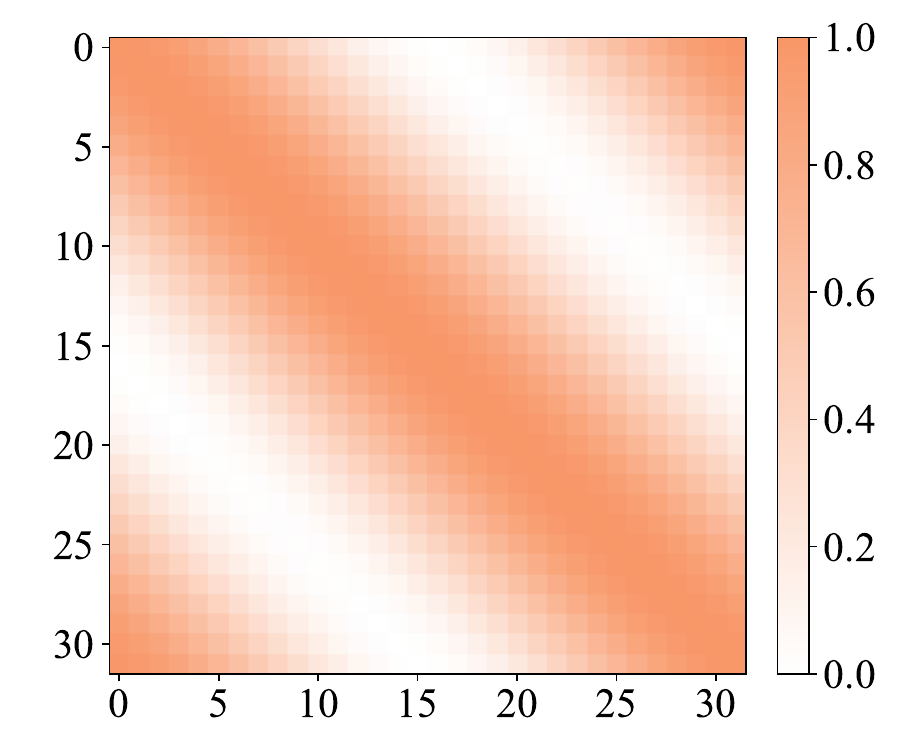}
    \caption{Geo-aware positional encoding}
    \label{fig:gape}
\end{subfigure}
\begin{subfigure}[b]{0.45\columnwidth}
    \includegraphics[width=\linewidth]{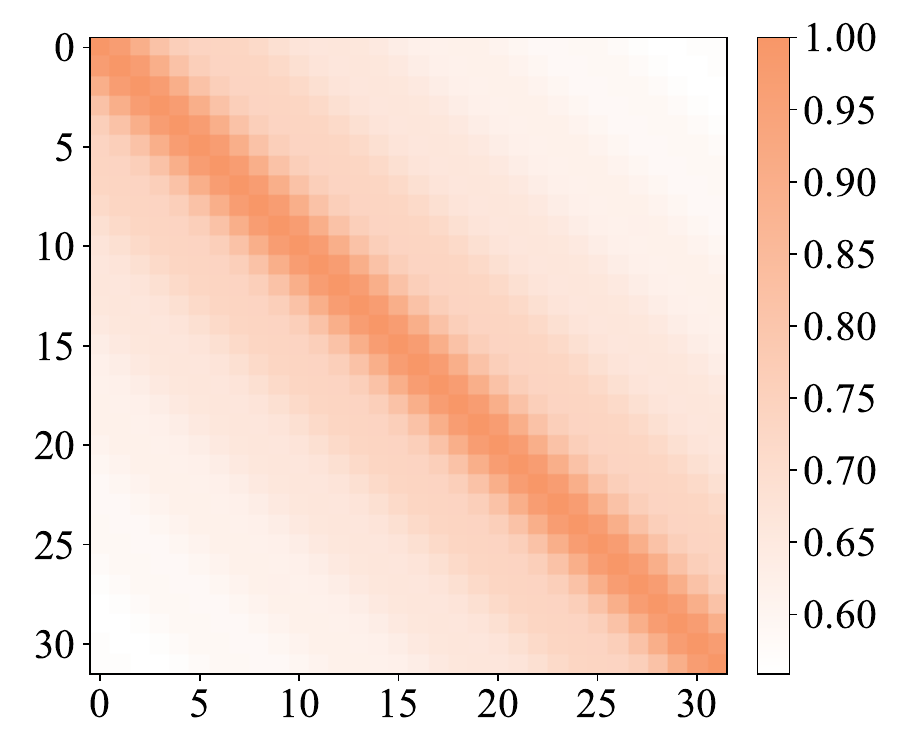}
    \caption{Rotary positional encoding}
    \label{fig:rope}
\end{subfigure}
\caption{Similarity matrices of GaPE and RoPE in the one-dimensional setting.}
\label{fig:compare}
\end{figure}

Figure~\ref{fig:compare} visualizes the one-dimensional positional similarity induced by GaPE and RoPE. GaPE preserves similarity across the longitude wrap-around boundary, whereas RoPE treats the two ends of the coordinate range as distant.

\begin{table}[htbp]
\centering
\caption{Cross-region generalization performance of ARGO under full-shot, few-shot, and zero-shot settings.}
\resizebox{\textwidth}{!}{
\begin{tabular}{cc||ccc|ccc|ccc}
\hline\hline
\multicolumn{2}{c||}{\textbf{Variable}}
& \multicolumn{3}{c|}{\textbf{T2m}}
& \multicolumn{3}{c|}{\textbf{U10}}
& \multicolumn{3}{c}{\textbf{V10}} \\
\hline
Metric & Lead Time
& Full-shot & Few-shot & Zero-shot
& Full-shot & Few-shot & Zero-shot
& Full-shot & Few-shot & Zero-shot \\
\hline\hline
\multirow{4}{*}{RMSE$\downarrow$}
& 1-day  & \textbf{1.02} & \underline{1.12} & 1.18 & \textbf{1.03} & \underline{1.18} & 1.24 & \textbf{1.05} & \underline{1.21} & 1.27 \\
& 4-day  & \textbf{1.77} & \underline{1.86} & 1.93 & \textbf{2.07} & \underline{2.15} & 2.22 & \textbf{2.11} & \underline{2.20} & 2.24 \\
& 7-day  & \textbf{2.59} & \underline{2.66} & 2.72 & \textbf{3.00} & \underline{3.06} & 3.14 & \textbf{3.10} & \underline{3.15} & 3.21 \\
& 10-day & \textbf{3.21} & \underline{3.30} & 3.39 & \textbf{3.43} & \underline{3.52} & 3.61 & \textbf{3.54} & \underline{3.64} & 3.70 \\
\hline
\multirow{4}{*}{ACC$\uparrow$}
& 1-day  & \textbf{0.94} & \underline{0.93} & 0.92 & \textbf{0.94} & \underline{0.92} & 0.91 & \textbf{0.94} & \underline{0.92} & 0.91 \\
& 4-day  & \textbf{0.83} & \underline{0.81} & 0.80 & \textbf{0.76} & \underline{0.74} & 0.72 & \textbf{0.76} & \underline{0.74} & 0.73 \\
& 7-day  & \textbf{0.63} & \underline{0.61} & \underline{0.61} & \textbf{0.48} & \underline{0.46} & 0.45 & \textbf{0.47} & \underline{0.45} & \underline{0.45} \\
& 10-day & \textbf{0.42} & \underline{0.39} & \underline{0.39} & \textbf{0.27} & \underline{0.25} & 0.24 & \textbf{0.26} & \underline{0.23} & \underline{0.23} \\
\hline\hline
\multicolumn{2}{c||}{\textbf{Variable}}
& \multicolumn{3}{c|}{\textbf{MSLP}}
& \multicolumn{3}{c|}{\textbf{Z500}}
& \multicolumn{3}{c}{\textbf{T850}} \\
\hline
Metric & Lead Time
& Full-shot & Few-shot & Zero-shot
& Full-shot & Few-shot & Zero-shot
& Full-shot & Few-shot & Zero-shot \\
\hline\hline
\multirow{4}{*}{RMSE$\downarrow$}
& 1-day  & \textbf{73.18} & \underline{79.56} & 85.83 & \textbf{60.66} & \underline{63.78} & 65.58 & \textbf{0.77} & \underline{0.87} & 0.92 \\
& 4-day  & \textbf{230.54} & \underline{235.14} & 249.41 & \textbf{236.76} & \underline{240.59} & 248.63 & \textbf{1.71} & \underline{1.78} & 1.82 \\
& 7-day  & \textbf{442.22} & \underline{446.03} & 448.21 & \textbf{462.51} & \underline{466.30} & 469.70 & \textbf{2.84} & \underline{2.89} & 2.94 \\
& 10-day & \textbf{564.75} & 571.90 & \underline{570.87} & \textbf{622.50} & \underline{629.11} & 637.29 & \textbf{3.71} & \underline{3.77} & 3.87 \\
\hline
\multirow{4}{*}{ACC$\uparrow$}
& 1-day  & \textbf{0.99} & \textbf{0.99} & \textbf{0.99} & \textbf{1.00} & \underline{0.99} & \underline{0.99} & \textbf{0.98} & \underline{0.97} & 0.96 \\
& 4-day  & \textbf{0.91} & \textbf{0.91} & \underline{0.90} & \textbf{0.93} & \textbf{0.93} & \underline{0.92} & \textbf{0.88} & \underline{0.87} & \underline{0.87} \\
& 7-day  & \textbf{0.66} & \textbf{0.66} & \textbf{0.66} & \textbf{0.73} & \textbf{0.73} & \textbf{0.73} & \textbf{0.67} & \underline{0.66} & \underline{0.66} \\
& 10-day & \underline{0.42} & 0.41 & \textbf{0.43} & 0.48 & \underline{0.49} & \textbf{0.50} & \textbf{0.41} & \underline{0.40} & \underline{0.40} \\
\hline\hline
\end{tabular}}
\label{table4}
\end{table}

\section{Per-variable Cross-region Generalization}

Table~\ref{table4} expands the aggregate comparison in Table~\ref{table2} into per-variable RMSE and ACC. Across the six variables, full-shot generally achieves the lowest RMSE, while few-shot and zero-shot results remain close to one another.

\section{\Revision{Evaluation across Regions and Spatial Extents}}
\label{app:multi_region_evaluation}

\Revision{We evaluate the same trained ARGO few-shot checkpoint on Europe ($30^\circ$--$65^\circ$N, $0^\circ$--$45^\circ$E), Australia ($44.75^\circ$S--$12.75^\circ$S, $120.25^\circ$--$174.75^\circ$E), Tropical Africa ($15^\circ$S--$20^\circ$N, $10^\circ$--$55^\circ$E), and the North Atlantic ($35.25^\circ$--$74.75^\circ$N, $12.25^\circ$W--$42.25^\circ$E), with East Asia ($25.25^\circ$--$59.75^\circ$N, $102.75^\circ$--$149.75^\circ$E) included as a reference. All evaluations use the 2020 test data, a $0.25^\circ$ regional grid, a $1.5^\circ$ global background, and the inference protocol in Appendix~\ref{app:implementation}, without target-specific fine-tuning. Regional training follows the globally sampled few-shot setting.}

\Revision{Table~\ref{tab:multi_region_evaluation} reports aggregate RMSE and ACC at lead times of 6 hours and 1, 3, and 7 days. Europe and Tropical Africa have identical grid dimensions but different geographical locations, while Australia, the North Atlantic, and East Asia provide additional window sizes and shapes. Across the five regions, ACC ranges from 0.75 to 0.88 at 3 days and from 0.58 to 0.65 at 7 days, supporting the application of a single checkpoint across different regional windows. Absolute RMSE varies with regional meteorological variability and should be interpreted alongside ACC when comparing regions.}

\begin{table}[htbp]
\centering
\caption{\Revision{Aggregate forecasting performance across different regions and window sizes using a single ARGO few-shot checkpoint without target-specific fine-tuning.}}
\label{tab:multi_region_evaluation}
\resizebox{\textwidth}{!}{%
\begin{tabular}{cc||cc|cc|cc|cc}
\hline\hline
\multirow{2}{*}{\textbf{Region}} & \multirow{2}{*}{\textbf{Grid size}}
& \multicolumn{2}{c|}{\textbf{6-hour}}
& \multicolumn{2}{c|}{\textbf{1-day}}
& \multicolumn{2}{c|}{\textbf{3-day}}
& \multicolumn{2}{c}{\textbf{7-day}} \\
\cline{3-10}
& & RMSE$\downarrow$ & ACC$\uparrow$
& RMSE$\downarrow$ & ACC$\uparrow$
& RMSE$\downarrow$ & ACC$\uparrow$
& RMSE$\downarrow$ & ACC$\uparrow$ \\
\hline\hline
Europe & $141\times181$ & 8.93 & 0.97 & 16.67 & 0.94 & 44.00 & 0.88 & 127.13 & 0.59 \\
Australia & $129\times219$ & 8.73 & 0.97 & 13.56 & 0.94 & 29.67 & 0.88 & 80.92 & 0.65 \\
Tropical Africa & $141\times181$ & 8.54 & 0.92 & 11.23 & 0.85 & 16.12 & 0.75 & 25.47 & 0.58 \\
North Atlantic & $159\times219$ & 9.15 & 0.97 & 18.15 & 0.95 & 50.71 & 0.88 & 151.15 & 0.58 \\
East Asia & $139\times189$ & 9.58 & 0.97 & 17.01 & 0.94 & 40.16 & 0.86 & 102.18 & 0.61 \\
\hline\hline
\end{tabular}}
\end{table}

\end{document}

%% file: math_commands.tex
\usepackage{amsmath,amsfonts,bm}

\def\eqref#1{equation~\ref{#1}}

\def\1{\bm{1}}

\DeclareMathAlphabet{\mathsfit}{\encodingdefault}{\sfdefault}{m}{sl}
\SetMathAlphabet{\mathsfit}{bold}{\encodingdefault}{\sfdefault}{bx}{n}

